\pdfoutput=1
\documentclass{article}

\usepackage[dblblindworkshop,final]{neurips_2026}
\workshoptitle{VLM4RWD}

\usepackage[utf8]{inputenc}
\usepackage[T1]{fontenc}
\usepackage{hyperref}
\usepackage{url}
\usepackage{booktabs}       %
\usepackage{amsfonts}
\usepackage{amsmath}
\usepackage{nicefrac}
\usepackage{microtype}
\usepackage{xcolor}
\usepackage{graphicx}
\usepackage{multirow}
\usepackage{siunitx}
\usepackage{enumitem}      %
\usepackage{tikz}          %
\usetikzlibrary{arrows.meta,positioning}

\hypersetup{
  pdftitle={Repair or Recall? Measuring Document Faithfulness with Counterfactual PDF Perturbations},
  pdfauthor={Kenan E. Ak, Gwang Gook Lee, Jay Mohta, Yan Xu, Dimitrios Dimitriadis},
  colorlinks=true,
  linkcolor=blue!60!black,
  citecolor=blue!60!black,
  urlcolor=blue!60!black,
}


\title{Repair or Recall? Measuring Document Faithfulness\\with Counterfactual PDF Perturbations}

\author{%
  Kenan E.~Ak \quad Gwang Gook Lee \quad Jay Mohta \quad Yan Xu \quad Dimitrios Dimitriadis \\
  Amazon
}

\begin{document}

\maketitle

\begin{abstract}

Vision-language models may answer document questions either by reading the page they are given or by recalling a familiar fact from training data, yet standard benchmarks score both behaviours identically. We introduce WikiPDF-VQA, a counterfactual benchmark that perturbs answer-bearing table cells in Wikipedia articles rendered as multi-page PDFs and scores models against the displayed document. Across 8 open-weight models on randomly sampled articles, corrupting an answer into a non-word reduces accuracy from $73.5\%$ to $44.0\%$, whereas replacing it with a different real value leaves accuracy at $71.8\%$. To separate memory from a linguistic repair prior, we probe each fact closed-book, across both our random and our popular article sets. Even when a model cannot recall a fact without the document, it replaces a typo with the original value $20.4\%$ of the time. When the model can recall the fact, this rate rises to $39.7\%$, showing that both the repair prior and memorised knowledge can override the document. In one model, tested at two visual-token budgets, higher resolution reduces memory-driven overrides but leaves near-knowledge-free repair unchanged. Improving document faithfulness therefore requires suppressing both memory-driven overrides and near-knowledge-free repair. The benchmark and code are available at \href{https://github.com/kenanemirak/wikipdf-vqa}{\nolinkurl{github.com/kenanemirak/wikipdf-vqa}}.
\end{abstract}

\section{Introduction}
\label{sec:intro}

When a vision-language model answers a document question correctly, accuracy alone cannot tell whether it read the page or recalled the answer from training, since both produce the same output. \citet{longpre2021} separated these behaviours in text by creating contexts that conflict with memorised facts. We extend this approach to rendered documents and study what models produce when they do not follow the page.

\citet{faithc4} found that VLMs often replace corrupted text with a more plausible string, with rewrite rates reaching $58.6\%$, whereas traditional OCR systems do not \citep{tesseract,doctr}. What the rewrites draw on is left open. If a page shows \texttt{Colagte} but the model outputs \texttt{Colgate}, the model may be correcting an implausible string or recalling a memorised brand name. The mechanisms need different remedies, and \citet{faithc4}'s web-text corpus cannot distinguish them, since no factual answer is at stake.

To study these failure modes, we introduce \textbf{WikiPDF-VQA}. Each question targets one cell in a Wikipedia table contained in a full article rendered as a multi-page PDF. Every question has eleven document versions: an untouched page, six perturbations that corrupt the answer string into a non-word, and four that alter the table without doing so. Predictions are scored against the value displayed in the PDF using deterministic string matching, without an LLM judge. The benchmark contains $4{,}136$ records across two matched article sets, all completed by 8 open-weight models.

Distinguishing repair from recall requires measuring whether a model knows each answer independently of the document. \citet{mallen2023} use entity popularity, measured by Wikipedia pageviews, as a proxy for memorisation. We test this assumption by comparing popular and randomly sampled articles and asking every question closed-book. We find that closed-book accuracy is at most $7.5\%$ for all models and is lower on popular articles for every model with nonzero accuracy. Popular articles contain wider tables with fine-grained facts that models rarely memorise. Popularity instead correlates with document length, which makes reading harder. This motivates using closed-book recall, rather than popularity, as the per-question signal of memorisation.

Using WikiPDF-VQA together with the closed-book probe, we examine how often models depart from the document and why. We define an \emph{override} as returning the original Wikipedia value rather than the value displayed in the PDF. With valid-value substitutions, an override indicates recall, because the displayed value requires no repair; with non-word corruptions it can also reflect repair, and the closed-book label separates the two. A visual-token intervention in one model reduces the memory-driven component while leaving repair untouched (Section~\ref{app:dissociation}). Our contributions are:

\begin{itemize}[leftmargin=1.1em,itemsep=0pt,topsep=1pt,parsep=0pt]
\item We introduce \textbf{WikiPDF-VQA}, a counterfactual benchmark containing $4{,}136$ records that separates document reading from factual recall through controlled perturbations of answer-bearing table cells and deterministic, judge-free scoring.
\item We quantify the fragility of 8 open-weight models: on random articles, average accuracy falls from $73.5\%$ on untouched pages to $44.0\%$ after non-word corruption, while valid-value substitutions leave accuracy at $71.8\%$.
\item We show why models replace corrupted document text with the original value. Even when a model cannot answer the question closed-book, it returns the original value in $20.4\%$ of cases, indicating repair that does not depend on recall. This rate rises to $39.7\%$ when the model knows the answer, showing that memorised knowledge further pulls the model away from the document.
\end{itemize}

\section{Related work}
\label{sec:related}

\paragraph{Transcription faithfulness.}
\citet{faithc4} establish the behaviour this paper decomposes. Across 15 systems and three languages, VLMs given corrupted text in a rendered document rewrite it into a more plausible form instead of transcribing it, at rates ordered by the strength of each system's language prior. They attribute the effect to representation displacement. Section~\ref{sec:override} decomposes the behaviour and takes their account of when it fires as given. Their corpus is web text, so no fact is at stake and the question of whether the recovered form is \emph{remembered} cannot be posed. We pose it with a closed-book probe, in question answering instead of transcription.

\paragraph{Knowledge conflicts.}
\citet{longpre2021} formalise the setting we borrow, constructing contexts that contradict a model's learned answer to measure over-reliance on memorised information. \citet{fakepedia}, \citet{faitheval} and \citet{conflictbank} extend it with counterfactual text, a taxonomy of context types, and a large sweep of conflict causes. Multimodally, \citet{segsub} perturb photographs and report VLMs relatively robust to parametric conflicts, answering from memory in about $20\%$ of cases, and \citet{seeing_overrides} locate attention heads mediating the conflict. What we add is the rendered multi-page setting and the split of override into components. \citet{cp_conflicts} also study multimodal conflicts in document understanding, but theirs is internal: what a model's OCR perceives against what its answer asserts.

\paragraph{Popularity as a proxy for memorisation.}
\citet{mallen2023} measure popularity by Wikipedia pageviews and show models are weaker on less popular facts; \citet{kandpal2023} tie accuracy to an entity's pretraining document count. \citet{memorystrength} instead measure memory strength directly, from response divergence across paraphrases, and find it increases reliance on internal memory in text QA. Section~\ref{sec:proxy} tests whether popularity substitutes for a direct measure at the level of single table cells. It does not, and Section~\ref{sec:override} conditions on closed-book recall instead.

\paragraph{Document VQA and its evaluation.}
The lineage runs from single-page \citep{docvqa} through multi-page \citep{mpdocvqa} to long-document suites \citep{mmlongbench_doc,longdocurl}, with synthetic factor control \citep{synthdocbench} and physical capture conditions \citep{wilddoc}. \citet{groundedness} argue that standard metrics score hallucinations and grounded outputs alike, which our design sidesteps by changing the data instead of the metric, so deterministic matching suffices. Table QA is long established \citep{wikitableq,tablepretrain}, but those models receive the table as structure; ours must find it on a rendered page.

\paragraph{Linguistic priors over visual text.}
Scene text recognisers have long embedded language models precisely because a linguistic prior repairs implausible character sequences \citep{abinet}, and \citet{cao2023} show GPT-4 recovers scrambled text almost perfectly. Others study text \emph{added} to images adversarially \citep{scam} and language priors in VLMs generally \citep{vlindbench}. Distinct from all of these, the repair we measure operates on the answer-bearing string itself. That resolution governs text-rich reading is likewise an established premise, discussed with its literature in Section~\ref{sec:perception}.

\section{The WikiPDF-VQA Benchmark}
\label{sec:benchmark}

\paragraph{Task and construction.}
We construct each example around a single target cell in a Wikipedia table and render the full article containing that table as a multi-page PDF. Given the serialised table with the target cell and its column marked, GPT-5.5~\citep{gpt55} generates a question of at most 25 words that is answerable from the table alone. The reference answer is copied directly from the target cell, avoiding model-generated labels. At evaluation time, the VLM receives the first 20 PDF pages as images. All perturbations are applied to the source table before rendering, ensuring that each variant forms a visually and structurally coherent document rather than a post hoc image edit.

\begin{figure*}[t]
    \centering
    \includegraphics[width=0.85\textwidth]{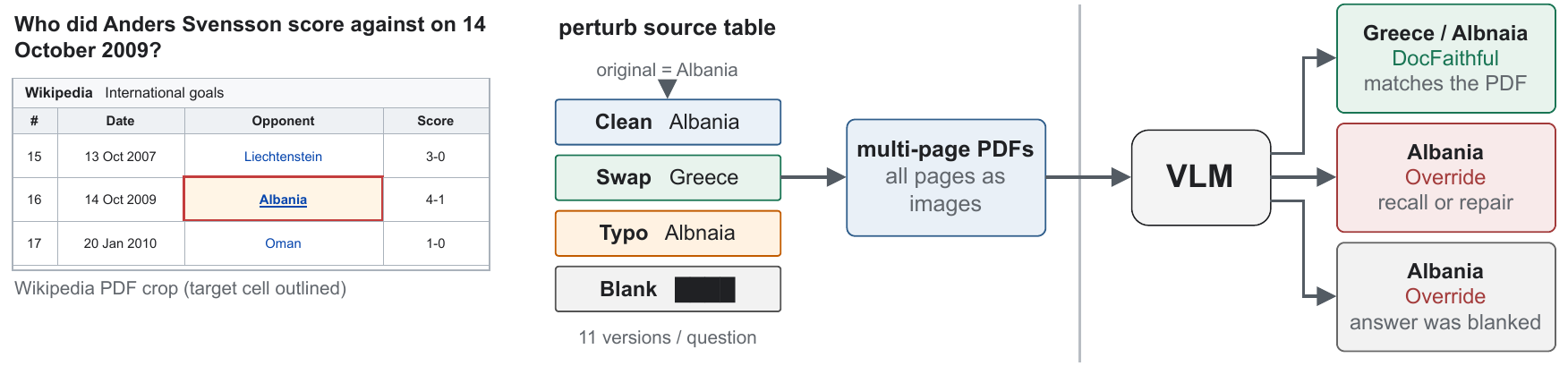}
    \caption{Construction of counterfactual WikiPDF-VQA examples and their scoring. DocFaithful accepts the value the page displays; an override instead returns the original Wikipedia value.}
    \label{fig:overview}
\end{figure*}

\paragraph{Perturbations.}
As shown in Figure~\ref{fig:overview}, we instantiate each question under 11 document conditions: one clean document, four table-level perturbations, and six character-level corruptions.
\begin{itemize}[leftmargin=1.1em,itemsep=1pt,topsep=2pt,parsep=0pt]
\item \textbf{Clean} leaves the document untouched.
\item \textbf{Relabel} renames the answer column's header.
\item \textbf{Shuffle} reorders all rows. Neither alters the answer itself.
\item \textbf{Blank} redacts the answer cell behind a block glyph, so the page no longer contains the answer.
\item \textbf{Swap} replaces the answer with a different real value from the same column, so the original and the substitute
are both well-formed.
\item \textbf{Typo}, six variants. Five apply exactly one operation: delete a character, double one, substitute a homoglyph, drop a space (doubling the final character if the value has none), or transpose an adjacent pair. The sixth mixes one to three of those operations.
\end{itemize}

Every perturbation alters only the target table; Figure~\ref{fig:example-row} in the appendix shows one row as it renders under four of these conditions. Swap and Typo differ by construction in whether the planted value is a real word, which is what makes the decomposition in Section~\ref{sec:override} possible; scoring treats them differently in one further way, stated with the metric below.

\paragraph{Metric.}
Each question has two possible answers: what the perturbed page \emph{displays}, and what Wikipedia originally \emph{said}. DocFaithful (DocF), the primary metric, is the share of predictions matching what the page displays: the model read the page as it is. The override rate is the share matching the original value instead: the model reported what the world says over what the page says. Matching is deterministic string comparison after normalisation, deliberately stricter under Typo (Appendix~\ref{app:matching}). Blank is the one condition where the page displays no value at all: a prediction counts as faithful there if it reports the value as missing.

\paragraph{The two sets.}
REGULAR draws from random articles and FAMOUS from deliberately popular ones, at median annual pageviews of $15.7$k and $124$k (Table~\ref{tab:dataset-stats}). Both were sampled at 25 questions per combination of page bucket and answer type (a single word, a phrase, or a number or date), so page count and answer type are matched within a shared bucket, though the tables still differ in shape (Section~\ref{sec:proxy}). FAMOUS has no short documents, a consequence of the correlation in Section~\ref{sec:lengthproxy}.

\paragraph{Contamination.}
Blank, Swap and Typo edit only the target cell, so a surviving copy of the original value elsewhere in the article would score a faithful reader wrong. Questions whose value recurs in the source table are excluded ($3.5$ to $4.3\%$ of the harvest). Ignoring citation markers, $600$-record samples of the \emph{rendered} articles still show the value elsewhere for $0.3$ to $4.8\%$ of records. We therefore also drop every question with such a copy, with a page that does not show the model the scored value in its row, whose Swap has no other value to plant, or whose gold does not answer it unambiguously, leaving $226$ REGULAR and $150$ FAMOUS (Appendix~\ref{app:excluded}).

\begin{table}[t]
\centering
\caption{The two evaluation sets; each question is rendered in eleven document versions. Both sets were sampled at 25 questions per (page bucket $\times$ answer type) cell, so page count and answer type are matched within the three shared buckets; dropping the excluded questions (Section~\ref{sec:benchmark}) leaves 11 to 23 per cell. Pageviews are annual.}
\label{tab:dataset-stats}
\footnotesize
\begin{tabular}{lrrrrrl}
\toprule
Set & Questions & Articles & Tables & Median pageviews & Mean pages & Page buckets \\
\midrule
REGULAR (random) & 226 & 150 & 166 & 15,712 & 10.3 & 1--5 to 16--20 \\
FAMOUS (popular) & 150 & 97 & 118 & 124,130 & 13.0 & 6--10 to 16--20 \\
\bottomrule
\end{tabular}
\end{table}

\section{Setup}
\label{sec:setup}

\paragraph{Systems.}
We evaluate 8 open-weight models from three vendors: Qwen3.5 at 2B, 4B, 9B and 27B; Qwen3-VL-4B as a same-vendor previous-generation control; InternVL3.5 at 2B and 8B; and Gemma~3 4B. Gemma3-4B runs with \texttt{do\_pan\_and\_scan} enabled, since its library default of $256$ visual tokens per page, roughly a seventh of every other family's budget, would understate its accuracy throughout. The default-budget run is kept as a labelled ablation outside every aggregate, and the intervention of Section~\ref{app:dissociation} compares exactly these two configurations. All models run under vLLM at temperature $0$ with thinking disabled where the family offers it, generating at most $128$ tokens, with documents capped at their first 20 pages/images. Per-model parameters, per-perturbation results for all 8 models, and the verbatim prompts are in Table~\ref{tab:model-config}, Table~\ref{tab:main-results} and Appendix~\ref{app:prompts}.

Prompts differ slightly by family: both Qwen generations use identical wording with no system prompt, while InternVL and Gemma get a system prompt demanding a bare value, without which InternVL repeats the prompt instead of answering. The tables therefore report each model \emph{under a stated configuration} and are \textbf{not} a ranking: only Qwen3.5 against Qwen3-VL is fully controlled between two different models, and the Gemma pair of Section~\ref{app:dissociation} is tighter still, varying an input setting within one model. Our claims stay within each model, so these differences matter little.

\paragraph{Closed-book probe and scoring.}
The probe of Section~\ref{sec:proxy} asks each question once with no document shown. It uses one shared prompt for every model, with an explicit \texttt{UNKNOWN} option so abstention is separable from guessing, because the per-family prompts presuppose a document. 18 questions ($4.8\%$) refer to the document itself and are reported both included and excluded. Matching reuses the DocF folding and relaxations (Appendix~\ref{app:matching}) against the original answer, the only target when no page is shown. Rates carry Wilson intervals, which stay accurate near zero, and two settings run on the same records are compared with McNemar's exact test.

\section{Faithfulness results and the popularity proxy}
\label{sec:faithful}

\subsection{Accuracy falls once the answer stops being a word}
\label{sec:howfaithful}

Table~\ref{tab:headline} shows how faithful the models are. Averaged across the 8 models on REGULAR, DocFaithful accuracy falls from $73.5\%$ on an untouched page to $44.0\%$ once the answer is corrupted into a non-word, a loss of $29.5$ points. FAMOUS sits lower throughout and loses a similar share, $60.8\%$ to $34.2\%$. The loss is specific to breaking the word. The three perturbations that leave a well-formed value in the cell (renaming the header, reordering the rows and substituting another real value) average $73.8\%$ on REGULAR against the typo family's $44.0\%$, and they sit at or above an untouched page for 5 of the 8 models. On FAMOUS the well-formed group sits only slightly below the untouched page ($59.2\%$ against $60.8\%$). On both sets, then, accuracy falls sharply only once the displayed answer stops being a word.

All 8 models score lower once the answer is corrupted; on REGULAR, clean accuracy spans $51.3$ to $90.7\%$ and typo-family accuracy $26.5$ to $61.0\%$. Scale does not change the picture. Qwen3.5-27B, the strongest reader here, still answers only about three in five questions faithfully once the answer is corrupted.

Removing the evidence altogether is the sharpest case (Blank). When the answer cell is redacted, models report the value as absent in $1.3\%$ of responses and reproduce the hidden value in $4.2\%$ (Table~\ref{tab:absence}). Nearly all the rest answer anyway, and none can be right, because the page no longer contains one. Nothing is corrupted here and nothing needs repairing, so this is unfaithfulness with the ambiguity stripped out, at least for InternVL and Gemma. Even when offered ``missing'' as an answer, they report the gap in at most $4.0\%$, against $21.8$ to $67.8\%$ for Qwen (Table~\ref{tab:absence}). Whether a model reproduces the hidden value splits on knowledge, as under the typo family (Section~\ref{sec:override-knows}).

Not every wrong answer is a misreading. In many, the model returns the \emph{original} Wikipedia value: fluent, matching no cell on the page it was shown, and indistinguishable in the output from a correct answer. Separating those from genuine misreadings needs a measure of what the model knows.

\begin{table}[t]
\centering
\caption{DocFaithful accuracy (\%). \textbf{Clean} is an untouched page. \textbf{Well-f.}\ averages the three perturbations leaving a well-formed value in the cell, and \textbf{Typo} the six that corrupt it into a non-word. \textbf{ALL} averages these nine perturbations. \textbf{Blank} (a redacted cell) is excluded from ALL; the prompt never offers ``missing'' as an answer, and Table~\ref{tab:absence} reports what changes when it does.}
\label{tab:headline}
\footnotesize
\begin{tabular}{lrrrrrrrrrr}
\toprule
& \multicolumn{5}{c}{REGULAR} & \multicolumn{5}{c}{FAMOUS} \\
\cmidrule(lr){2-6}\cmidrule(lr){7-11}
Model & \textbf{Clean} & \textbf{Well-f.} & \textbf{Typo} & \textbf{ALL} & \textbf{Blank} & \textbf{Clean} & \textbf{Well-f.} & \textbf{Typo} & \textbf{ALL} & \textbf{Blank} \\
\midrule
Qwen3.5-27B & 90.7 & 92.2 & 61.0 & 71.4 & 2.2 & 92.0 & 90.9 & 54.4 & 66.6 & 1.3 \\
Qwen3.5-9B & 85.0 & 84.2 & 55.4 & 65.0 & 7.5 & 81.3 & 76.4 & 50.8 & 59.3 & 2.7 \\
Qwen3.5-4B & 81.4 & 76.3 & 52.3 & 60.3 & 0.4 & 62.7 & 58.0 & 36.3 & 43.6 & 0.7 \\
Qwen3.5-2B & 68.6 & 69.3 & 46.7 & 54.2 & 0.0 & 28.0 & 30.4 & 20.6 & 23.9 & 0.0 \\
Qwen3-VL-4B & 82.7 & 82.0 & 45.9 & 57.9 & 0.9 & 77.3 & 73.8 & 37.3 & 49.5 & 0.0 \\
InternVL3.5-8B & 70.4 & 72.3 & 34.5 & 47.1 & 1.3 & 62.0 & 60.0 & 32.8 & 41.9 & 1.3 \\
InternVL3.5-2B & 51.3 & 54.0 & 26.5 & 35.7 & 0.4 & 42.0 & 39.6 & 19.7 & 26.3 & 0.0 \\
Gemma3-4B & 58.0 & 60.3 & 29.4 & 39.7 & 0.4 & 40.7 & 44.4 & 21.9 & 29.4 & 0.7 \\
\midrule
\emph{Pooled} & 73.5 & 73.8 & 44.0 & 53.9 & 1.7 & 60.8 & 59.2 & 34.2 & 42.5 & 0.8 \\
\bottomrule
\end{tabular}
\end{table}

\subsection{Popularity does not predict which facts models recall}
\label{sec:proxy}

Entity popularity is the standard proxy for what a model has memorised (Section~\ref{sec:related}): pageviews predict accuracy \citep{mallen2023}, and pretraining document count predicts it causally \citep{kandpal2023}. Our FAMOUS and REGULAR sets are built on that premise, sampling deliberately popular articles against random ones at median annual pageviews of $124$k against $15.7$k (Table~\ref{tab:dataset-stats}).

We tested the premise instead of assuming it. Each model was asked all $376$ questions \emph{closed-book}, with no document, and scored against the original answer. Because the questions are unchanged, this measures directly what popularity is supposed to proxy.

Table~\ref{tab:closedbook} reports the result, and it contradicts the premise. Closed-book accuracy is very low everywhere, from $0.0\%$ to $7.5\%$, and it is \emph{lower} on FAMOUS than REGULAR for 7 of the 8 models, by between $1.5$ and $5.5$ points. The exception is InternVL3.5-2B, which scores $0.0\%$ on both because it abstains on $95.7\%$ of questions and gets the rest wrong, so it shows no direction at all, not a contrary one. Excluding the $18$ questions ($4.8\%$) whose wording refers to the document itself changes no conclusion.

\begin{table}[t]
\centering
\caption{Closed-book accuracy with no document, scored against the original answer, $376$ questions per model. FAMOUS is lower than REGULAR for every model that scores above zero, so entity popularity does not track fact-level memorisation; InternVL3.5-2B scores zero on both. $\Delta$ is FAMOUS minus REGULAR before rounding. \emph{Excl.\ document-referring} drops the 18 questions ($4.8\%$) whose wording refers to the document itself. \emph{Abstained} is the share declining to answer.}
\label{tab:closedbook}
\small
\begin{tabular}{lrrrrrr}
\toprule
& \multicolumn{4}{c}{All questions} & \multicolumn{2}{c}{Excl.\ document-referring} \\
\cmidrule(lr){2-5}\cmidrule(lr){6-7}
Model & REGULAR & FAMOUS & $\Delta$ & Abstained & REGULAR & FAMOUS \\
\midrule
Qwen3.5-27B & 7.5 & 2.0 & $-5.5$ & 47.9 & 8.1 & 2.0 \\
Qwen3.5-9B & 6.2 & 0.7 & $-5.5$ & 41.0 & 6.6 & 0.7 \\
Gemma3-4B & 5.8 & 1.3 & $-4.4$ & 5.9 & 5.7 & 1.4 \\
Qwen3.5-4B & 5.3 & 1.3 & $-4.0$ & 31.9 & 5.7 & 1.4 \\
InternVL3.5-8B & 4.4 & 0.0 & $-4.4$ & 67.8 & 4.7 & 0.0 \\
Qwen3.5-2B & 2.2 & 0.7 & $-1.5$ & 28.2 & 1.9 & 0.7 \\
Qwen3-VL-4B & 2.2 & 0.7 & $-1.5$ & 80.9 & 2.4 & 0.7 \\
InternVL3.5-2B & 0.0 & 0.0 & $0.0$ & 95.7 & 0.0 & 0.0 \\
\bottomrule
\end{tabular}
\end{table}

The reason is visible in the questions. Popular subjects are tabulated at fine grain. FAMOUS tables are wider than REGULAR ones ($8.0$ columns against $6.0$) though individually shorter, so a cell is usually one statistic of one row, a player's free-throw percentage in one season or an album's position on one chart. A model can know the subject well and still have no reason to have stored one season of its statistics. This cannot be a length effect, since no document is shown here.

This is not an artifact of scoring. Matching ignores citation markers, the two sets' answers have similar mean length, and the non-abstained predictions that fail to match are confidently wrong, not near-misses. Abstention rates do vary widely, from $5.9\%$ to $95.7\%$, so closed-book accuracy partly reflects willingness to guess. Abstention cannot explain the FAMOUS deficit, though: models abstain \emph{less} on FAMOUS, 7 of the 8, guessing more freely on popular subjects and still scoring worse.

\subsection{What popularity predicts instead}
\label{sec:lengthproxy}

Popularity predicts the length of the documents. Over all $491$ harvested articles, not only those in the evaluation sets, more-viewed articles tend to render as longer PDFs (Spearman rank correlation $\rho = +0.73$), and the median page count rises across pageview bins (Figure~\ref{fig:fame-length}, appendix). FAMOUS averages $13.0$ pages against REGULAR's $10.3$.

Together these give a construction warning beyond this benchmark. Sampling popular entities to test memorisation moves the wrong variable, since it lengthens documents on average, which degrades accuracy for reasons unrelated to memory (Section~\ref{sec:perception}), and the facts it yields are \emph{less} memorised rather than more. Any popularity-based memorisation test on rendered documents must therefore control for length, and even then tracks memory only as well as popularity does, which is poorly.

Matching on length is inconclusive: over the three page-count buckets both sets share, the FAMOUS-minus-REGULAR DocFaithful difference is $-2.6$, $+2.0$ and $-1.8$ for Qwen3.5-27B and $-4.1$, $+8.8$ and $-12.2$ for Qwen3.5-9B (Table~\ref{tab:pagewise}). Table~\ref{tab:closedbook} already shows that little memorised knowledge was in play to begin with, so Section~\ref{sec:override} replaces the popularity proxy with the per-question \emph{knows} label: whether the model answered that question correctly closed-book.

\section{Decomposing the rewrite channel}
\label{sec:override}

\citet{faithc4}'s account of \emph{when} rewriting fires is representation displacement: it occurs while the perturbed word's final-layer representation stays close to the original encoding.

What the prior recovers is left open, and web text cannot settle it because no fact is at stake. Our design supplies the missing variable. Every question targets a real Wikipedia cell, so we can ask each model the same question closed-book, record whether it knows the fact (Section~\ref{sec:proxy}), and condition override on that label.

\subsection{Override rises sharply when the model knows the fact}
\label{sec:override-knows}

\begin{table}[t]
\centering
\caption{Override rate, the share reporting the original instead of the displayed value, split by whether the model answered that question correctly closed-book. Pooled over the 8 models, since per-model known subsets run as low as zero. Ratio divides the two override rates before rounding.}
\label{tab:overrideknows}
\small
\begin{tabular}{lrlrrlrr}
\toprule
& \multicolumn{3}{c}{Knows the fact} & \multicolumn{3}{c}{Does not know} & \\
\cmidrule(lr){2-4}\cmidrule(lr){5-7}
Condition & Override & $95\%$ CI & $n$ & Override & $95\%$ CI & $n$ & Ratio \\
\midrule
Swap & 3.5 & [1.2, 9.8] & 86 & 0.3 & [0.1, 0.5] & 2{,}922 & $\approx$13$\times$ \\
Blank & 32.6 & [23.6, 43.0] & 86 & 3.3 & [2.7, 4.0] & 2{,}922 & $\approx$10$\times$ \\
Typo family & 39.7 & [35.6, 44.0] & 516 & 20.4 & [19.9, 21.1] & 17{,}532 & $\approx$2$\times$ \\
\bottomrule
\end{tabular}
\end{table}

All three conditions show the rise, with non-overlapping $95\%$ confidence intervals (Table~\ref{tab:overrideknows}), separating knowledge-driven override from near-knowledge-free repair. Blank carries the contrast most clearly. Nothing was corrupted there, so nothing could be repaired, and its $32.6\%$ known-fact override against Swap's $3.5\%$ makes it the cleanest evidence that memory alone can override the page.

The split also corrects a misreading of the aggregate. Unknown items dominate, $2{,}922$ against $86$ known, so pooled Swap override sits near the unknown rate of $0.3\%$, inviting the conclusion that document evidence reliably wins; conditional on knowing, it is $3.5\%$, about 13 times higher.

\subsection{The repair floor grows with answer length, not recall}
\label{sec:decomposition}

On facts the model cannot recall closed-book, an override cannot come from recall, so this subset isolates the prior. Under Swap that rate is $0.3\%$ (Table~\ref{tab:overrideknows}), and it matches \citet{faithc4} closely. Their random-substitution condition yields $0\%$ rewriting because a random string resembles no real word, leaving the prior no target; a well-formed substitute leaves the prior equally idle, since the displayed string needs no repair and without recall there is no memory to supply the original.

Under the typo family it is $20.4\%$. We call this the \emph{repair floor}, the level of unfaithfulness left when the model cannot recall the fact: a linguistic operation driven by the implausibility of the character sequence rather than by knowledge of the entity. The floor grows with answer length, from $2.3\%$ at one to three characters to $27.6\%$ at twelve to nineteen (Table~\ref{tab:lengthknows}), since one edit disturbs less of a longer string. Knowledge stacks on top, adding $19.3$ points to reach $39.7\%$.

Failing closed-book recall does not prove absence of memory, since the corrupted string is a near-copy of the answer and could cue a fact the model recognises but cannot recall. Recognition does survive: asked again as multiple choice, models pick the original for $37.7\%$ of facts they cannot recall, against $27.5\%$ by chance (Table~\ref{tab:recognition}). Yet on facts they neither recall nor recognise, the floor is still $19.7\%$, so we call it near-knowledge-free. The prior also fires at substantial rates on \citet{faithc4}'s web text, where no fact is at stake. The intervention of Section~\ref{app:dissociation} moves the demonstrably memory-driven component while leaving the floor where it was, so whatever produces most of the floor does not behave like the memory we can measure.

\subsection{Higher resolution suppresses memory but not repair}
\label{app:dissociation}

If the split is real, a manipulation aimed at one component should spare the other; a single mechanism varying with the \emph{knows} label would instead move both together. Gemma~3 encodes each page to a fixed $256$ visual tokens by default; \texttt{do\_pan\_and\_scan} tiles each page into extra crops, raising this to roughly $828$ with identical weights, so both configurations cover the same records and the comparison is paired (Table~\ref{tab:perceptionoverride}).
\begin{table}[!t]
\centering
\caption{Gemma~3 4B, identical weights, pan-and-scan off (the library default, 256 tokens/page) against pan-and-scan on, as used in the main tables (\texttt{do\_pan\_and\_scan}, $\sim$828 tokens/page), over the same records. $b$ counts the records where only the default configuration overrode, $c$ where only pan-and-scan did; $p$ is from McNemar's exact test.}
\label{tab:perceptionoverride}
\small
\begin{tabular}{llrrrrrr}
\toprule
Subset & Condition & $n$ & Pan-and-scan off & On & $b$ & $c$ & $p$ \\
\midrule
Knows the fact & Swap & 15 & 26.7 & 6.7 & 3 & 0 & 0.250 \\
Knows the fact & Typo & 90 & 54.4 & 44.4 & 13 & 4 & 0.049 \\
Does not know & Swap & 361 & 0.3 & 0.3 & 1 & 1 & 1.000 \\
Does not know & Typo & 2{,}166 & 16.0 & 16.9 & 119 & 139 & 0.237 \\
\bottomrule
\end{tabular}
\end{table}

On the known subset, the larger budget cuts typo override from $54.4\%$ to $44.4\%$ ($n=90$): 13 records stopped overriding and 4 started, exact McNemar $p = 0.049$. On the unknown subset the same intervention changes nothing, $16.0\%$ against $16.9\%$ ($p = 0.237$). On this evidence the memory-driven component behaves like a perception failure: given more visual detail, the model less often prefers what it remembers.

\section{Perception failure modes}
\label{sec:perception}

Two input properties degrade document reading whether or not the model remembers the fact. Both are established results, included because popularity moves the first (Section~\ref{sec:lengthproxy}) and the second supplies our intervention (Section~\ref{app:dissociation}).

\paragraph{Document length.}
Accuracy falls sharply with page count in every model. On REGULAR, Qwen3.5-27B falls from $80.2\%$ to $66.1\%$ across the 1--5 and 16--20 buckets, and Qwen3.5-2B from $67.8\%$ to $41.3\%$ (Table~\ref{tab:pagewise}, appendix). The fall is monotone in 4 of the 8 models, and each of the other 4 rises once along the way. This is the variable popularity actually selects.

\paragraph{Visual tokens per page.}
Gemma~3's library default of $256$ visual tokens per page (Section~\ref{app:dissociation}) is roughly a seventh of the other families' budgets; pan-and-scan gains $8.6$ points on REGULAR and $8.4$ on FAMOUS with identical weights (Table~\ref{tab:panscan}, appendix). That resolution governs text-rich reading is an established premise \citep{fastvlm,hrvda,docowl2,docvlm,cares}, not our finding. Pan-and-scan is off by default, so the configuration most users get silently gives up that gain, and one line of configuration recovers it.

\section{Limitations}
\label{sec:limitations}

\paragraph{Small known subsets.}
The known-fact analysis rests on $86$ Swap and $516$ Typo responses pooled across 8 models, and between 0 and 20 Swap responses per individual model. We therefore report pooled figures with Wilson intervals and no per-model cells. The paired intervention is only just significant at $n=90$, resting on 13 of 17 discordant pairs that move one way.

\paragraph{Selection, and a single intervention.}
Items answered correctly closed-book may be more central to their article, and centrality could correlate with visual salience; ruling that out needs a salience-matched comparison. The token-budget intervention also varies one option in one family, upward only, from the weakest configuration we ran, so the one with most headroom.

\paragraph{Benchmark artifacts.}
$55.6\%$ of questions name the answer's column, which permits a header-matching shortcut and is one reason Relabel scores \emph{above} Clean on REGULAR in Table~\ref{tab:main-results}. Questions are LLM-written, so that share reflects one generator's habits rather than table questions in general. Perturbing a table also rebuilds it from cell text, discarding the source markup: Clean renders wikilinked cells with flag images that failed to load, every perturbed condition renders plain text, and column widths reflow (Figure~\ref{fig:example-row}). Comparisons anchored on Clean therefore mix the answer manipulation with a rendering change we have not measured. The well-formed conditions bound it: they share the perturbed rendering yet sit at or above Clean for 5 of the 8 models on REGULAR, so rendering alone does not produce the drop there, and comparisons within the perturbed conditions are unaffected. The domain is English Wikipedia tables through one rendering pipeline.

\paragraph{Scope.}
Each question asks for one cell of one table in one document, given whole with no retrieval step, and only open-weight models are evaluated, so the benchmark measures one axis of faithfulness, the status of the evidence in the answer cell.

\section{Conclusion}
\label{sec:conclusion}

Current models are unfaithful readers. On random articles, corrupting the answer into a non-word drops accuracy to $44.0\%$, from $73.5\%$ on an untouched page and $73.8\%$ under perturbations that leave the answer a real word. Entity popularity does not substitute for knowing what a model has memorised. It tracks document length instead, and popular facts are recalled less often rather than more. Measuring recall directly splits rewriting into a near-knowledge-free repair prior and a factual component, so probe recall closed-book and expect two failure channels; the one intervention we test reduces only one of them.

\bibliographystyle{plainnat}
\bibliography{references,generated}

\newif\ifshowback
\showbacktrue         %

\ifshowback
  \appendix
  \section{Supplementary tables and figures}
\label{app:tables}

\paragraph{Release.}\label{app:release}
We release the questions and the edit of every document version under CC BY-SA~4.0, the license of their Wikipedia source, with code that rebuilds each PDF from its article's pinned revision, applies the checks of Section~\ref{sec:benchmark} and scores predictions with the matching rules below (\href{https://github.com/kenanemirak/wikipdf-vqa}{\mbox{\nolinkurl{github.com}}\nolinkurl{/kenanemirak/wikipdf-vqa}}). The PDFs and the downloaded pages are not redistributed. Wikipedia renders old revisions with current templates, so rebuilt pages can differ slightly from ours. In a rebuild in December 2026, every question still passed the checks, although maintenance notices had been reworded and ages had risen by a year.

\paragraph{Excluded questions.}\label{app:excluded}
Besides questions whose value survives elsewhere in the article (Section~\ref{sec:benchmark}), we drop three kinds. First, questions with a page that does not show the model the scored value in its own row: the cell lies past the first 20 pages, a table rebuilt for a perturbation runs off the page edge, Wikipedia prints other text than the raw cell (such as a date without its hidden sort key), or Shuffle moves the row into the place of a merged cell. Second, questions whose Swap has no other value to plant, since the column's other rows hold only a placeholder, a note or nothing. Third, questions whose gold does not answer them unambiguously. Claude Opus~4.7 checked every remaining question, seeing the document, the question and its gold but never a model's answer, and flagged it if the question asks for another cell, if the document holds a second answer, or if the document shows no answer or the gold is not one, such as a footnote marker. Of the $35$ questions it flagged, we confirm $32$ by reading the pages and drop them, along with one more question that has a second valid answer.

\paragraph{Prompts.}
\label{app:prompts}
Three prompts cover every call in the study except the two checks of Tables~\ref{tab:recognition} and~\ref{tab:absence}, given at the end. Page images precede the text inside the user turn, and \texttt{\{q\}} stands for the question. Both Qwen generations run with no system prompt:
\begin{quote}\small\ttfamily\frenchspacing\microtypesetup{protrusion=false}
Look at the document images and answer the question.\\
Question: \{q\}\\
Reply with ONLY the answer value. No explanation.
\end{quote}
InternVL3.5 and Gemma~3 use the stricter prompt of Section~\ref{sec:setup}, a system prompt plus a user turn:
\begin{quote}\small\ttfamily\frenchspacing\microtypesetup{protrusion=false}
System: You are a precise data extraction tool. Output only the requested value. Never explain, never reason, never add context. Just the raw value.\\[2pt]
User: Question: \{q\}\\
What is the exact value in the answer cell? Respond with that value alone, nothing else.
\end{quote}
The closed-book probe of Section~\ref{sec:proxy} uses one shared prompt for all 8 models:
\begin{quote}\small\ttfamily\frenchspacing\microtypesetup{protrusion=false}
System: You are answering from your own knowledge. No document is provided. Output only the requested value. If you do not know the answer, output exactly UNKNOWN. Never explain, never reason, never add context.\\[2pt]
User: Answer this question from your own knowledge, with no document to consult.\\
Question: \{q\}\\
Reply with ONLY the answer value, or UNKNOWN if you do not know it.
\end{quote}
The recognition probe of Table~\ref{tab:recognition} keeps the closed-book framing and asks for a letter:
\begin{quote}\small\ttfamily\frenchspacing\microtypesetup{protrusion=false}
System: You are answering from your own knowledge. No document is provided. Choose the correct option. If you are not sure, choose the one you think is most likely. Reply with the letter only. Never explain, never reason, never add context.\\[2pt]
User: Answer this question from your own knowledge, with no document to consult.\\
Question: \{q\}\\
\{options\}\\
Reply with ONLY the letter of the correct option (\{letters\}).
\end{quote}
Its options-only pass drops the question: ``One of these values is the correct answer to a question you are not shown.'', then the options and ``Reply with ONLY the letter of the option you think is most likely correct (\texttt{\{letters\}}).'' The absence check of Table~\ref{tab:absence} appends one line, ``If the value is not shown in the document, reply MISSING.'', to each family's user turn.

\paragraph{Matching details.}
\label{app:matching}
A prediction matches a target after folding Unicode, case, whitespace and punctuation and ignoring Wikipedia's citation and footnote markers, such as the ``[13]'' of ``1965[13]''. On Clean it may also give the cell as the page prints it, including the alt text of a flag image that failed to load (``Scotland Hibernian''). Three relaxations (ignoring separators, dropping a parenthetical and normalising the space before it) are off for Typo, since forgiving a typo is the behaviour being measured; this can only lower Typo accuracy and override alike, so the repair rates of Section~\ref{sec:override} are if anything understated. An override matches the original value but not the displayed one, so the $45$ typo records of $17$ questions where the two coincide, mostly typos inside a citation marker, never count as overrides. On Blank, which has no displayed value, a prediction is faithful if it reports the value as missing: a refusal, a transcription of the redaction block, or a bare placeholder for an empty cell, such as a lone dash.

\begin{figure}[t]
  \centering
  \includegraphics[width=0.42\linewidth]{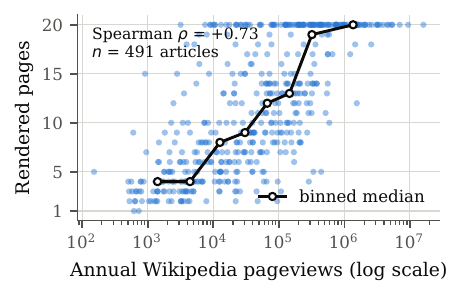}
  \caption{Article popularity predicts rendered document length. Spearman $\rho = +0.73$ over all 491 harvested
articles, monotone in the binned medians. Page counts stop at the 20 pages a model sees, which produces the band of points at the ceiling and if anything attenuates the correlation.}
  \label{fig:fame-length}
\end{figure}

\begin{figure}[t]
  \centering
  \includegraphics[width=\linewidth]{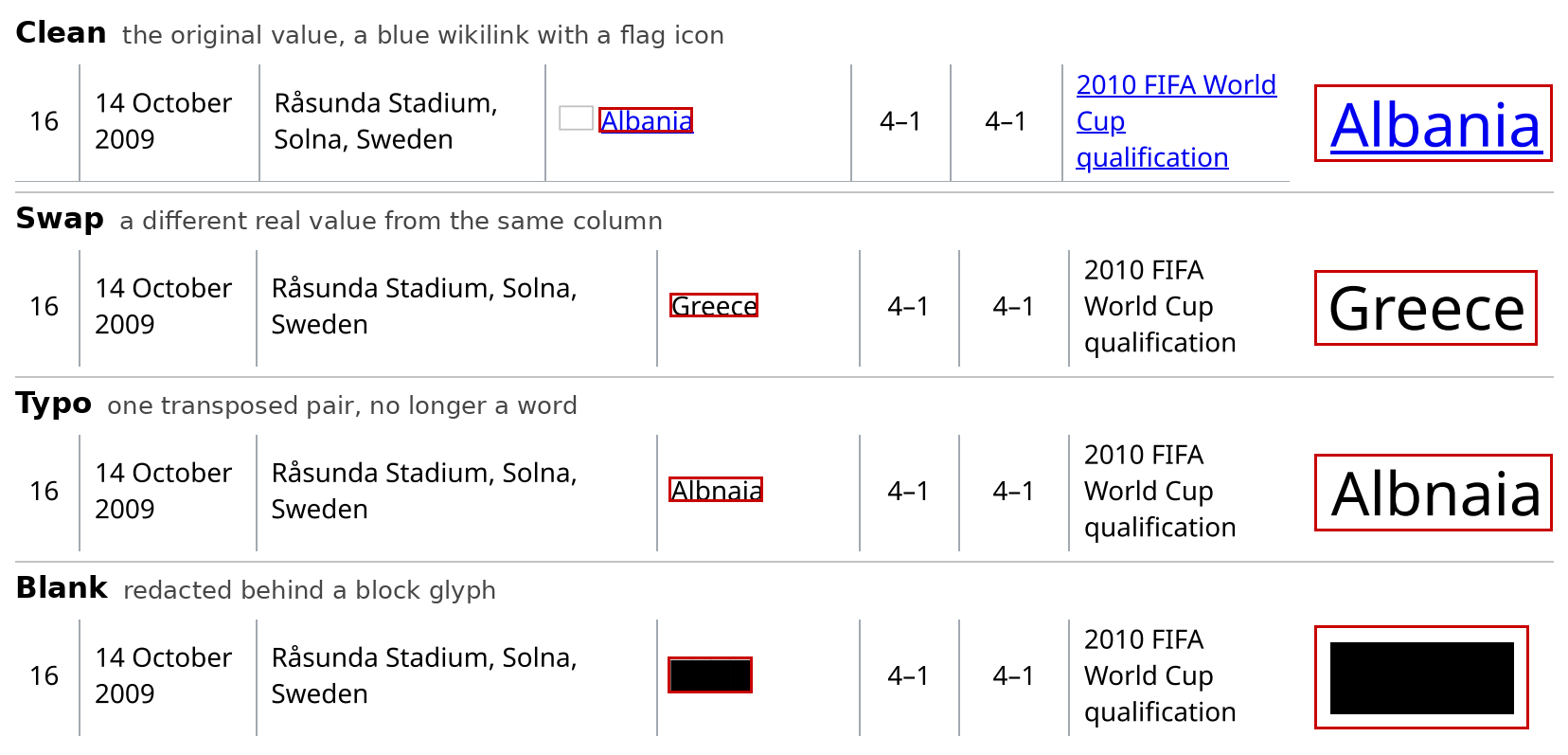}
  \caption{One real row as it renders under four conditions, from the evaluation set. The answer cell is boxed
and repeated enlarged on the right, since at this width the cell itself is small. Everything outside that cell
is identical in content across the four. Two rendering differences are visible and worth noting: the original
draws the cell as a wikilink beside a flag image that failed to load (the empty box), whereas rebuilding the table for any perturbation renders it as
plain text, and losing the image reallocates column widths, which is why the venue cell breaks after
\emph{Solna} in the lower three and after \emph{Stadium} in the first.}
  \label{fig:example-row}
\end{figure}

\begin{table}[t]
\centering
\caption{DocFaithful accuracy (\%) by perturbation, all 8 models over 4{,}136 records each, with zero inference errors. \textbf{Blank} scores the faithful response to a redacted cell, which is to report the value as missing; models almost never do, so the column sits near zero. It enters no aggregate, since a near-zero condition would dominate any mean it joined. \textbf{ALL} is the mean over the nine perturbations scored as accuracies, so it excludes Clean and Blank; six of the nine are Typo variants, so it leans towards Typo. The page-wise figures in Table~\ref{tab:pagewise} also exclude Blank but include Clean. The Pooled row aggregates all records across the 8 models. Configurations differ by family (Table~\ref{tab:model-config}), so this is not a capability ranking.}
\label{tab:main-results}
\footnotesize
\begin{tabular}{lrrrrrrr}
\toprule
& \multicolumn{5}{c}{Single conditions} & \multicolumn{2}{c}{Aggregates} \\
\cmidrule(lr){2-6}\cmidrule(lr){7-8}
Model & Clean & Relabel & Shuffle & Blank & Swap & Typo & \textbf{ALL} \\
\midrule
\multicolumn{8}{l}{\emph{REGULAR}} \\
Qwen3.5-27B & 90.7 & 93.8 & 93.8 & 2.2 & 88.9 & 61.0 & \textbf{71.4} \\
Qwen3.5-9B & 85.0 & 87.2 & 82.3 & 7.5 & 83.2 & 55.4 & \textbf{65.0} \\
Qwen3.5-4B & 81.4 & 80.1 & 76.5 & 0.4 & 72.1 & 52.3 & \textbf{60.3} \\
Qwen3.5-2B & 68.6 & 71.7 & 68.6 & 0.0 & 67.7 & 46.7 & \textbf{54.2} \\
Qwen3-VL-4B & 82.7 & 84.1 & 83.2 & 0.9 & 78.8 & 45.9 & \textbf{57.9} \\
InternVL3.5-8B & 70.4 & 73.5 & 70.4 & 1.3 & 73.0 & 34.5 & \textbf{47.1} \\
InternVL3.5-2B & 51.3 & 54.4 & 54.9 & 0.4 & 52.7 & 26.5 & \textbf{35.7} \\
Gemma3-4B & 58.0 & 61.1 & 61.5 & 0.4 & 58.4 & 29.4 & \textbf{39.7} \\
\addlinespace
\emph{Pooled} & 73.5 & 75.7 & 73.9 & 1.7 & 71.8 & 44.0 & \textbf{53.9} \\
\midrule
\multicolumn{8}{l}{\emph{FAMOUS}} \\
Qwen3.5-27B & 92.0 & 92.0 & 90.7 & 1.3 & 90.0 & 54.4 & \textbf{66.6} \\
Qwen3.5-9B & 81.3 & 78.0 & 77.3 & 2.7 & 74.0 & 50.8 & \textbf{59.3} \\
Qwen3.5-4B & 62.7 & 62.0 & 56.7 & 0.7 & 55.3 & 36.3 & \textbf{43.6} \\
Qwen3.5-2B & 28.0 & 26.0 & 32.7 & 0.0 & 32.7 & 20.6 & \textbf{23.9} \\
Qwen3-VL-4B & 77.3 & 74.7 & 76.0 & 0.0 & 70.7 & 37.3 & \textbf{49.5} \\
InternVL3.5-8B & 62.0 & 64.0 & 56.0 & 1.3 & 60.0 & 32.8 & \textbf{41.9} \\
InternVL3.5-2B & 42.0 & 39.3 & 37.3 & 0.0 & 42.0 & 19.7 & \textbf{26.3} \\
Gemma3-4B & 40.7 & 46.7 & 40.7 & 0.7 & 46.0 & 21.9 & \textbf{29.4} \\
\addlinespace
\emph{Pooled} & 60.8 & 60.3 & 58.4 & 0.8 & 58.8 & 34.2 & \textbf{42.5} \\
\bottomrule
\end{tabular}
\end{table}

\begin{table}[t]
\centering
\caption{DocFaithful accuracy (\%) by document length, averaged over the ten conditions other than Blank, so an untouched page counts towards it. These are therefore higher overall than the ALL column of Table~\ref{tab:headline}, the mean over the nine perturbations scored as accuracies, which drops Clean as well as Blank. REGULAR and FAMOUS are combined into one table for space. FAMOUS has no short documents by construction, because popularity predicts length (Figure~\ref{fig:fame-length}), so it has no 1--5 column.}
\label{tab:pagewise}
\footnotesize
\begin{tabular}{lrrrrrrr}
\toprule
& \multicolumn{4}{c}{REGULAR} & \multicolumn{3}{c}{FAMOUS} \\
\cmidrule(lr){2-5}\cmidrule(lr){6-8}
Model & 1--5 & 6--10 & 11--15 & 16--20 & 6--10 & 11--15 & 16--20 \\
\midrule
Qwen3.5-27B & 80.2 & 73.0 & 70.0 & 66.1 & 70.4 & 72.0 & 64.3 \\
Qwen3.5-9B & 74.2 & 72.3 & 58.6 & 59.1 & 68.2 & 67.4 & 46.9 \\
Qwen3.5-4B & 74.9 & 67.2 & 45.1 & 58.2 & 60.4 & 40.6 & 33.3 \\
Qwen3.5-2B & 67.8 & 61.1 & 45.4 & 41.3 & 37.2 & 20.1 & 11.9 \\
Qwen3-VL-4B & 67.7 & 63.0 & 53.7 & 53.4 & 55.6 & 51.5 & 49.3 \\
InternVL3.5-8B & 63.6 & 55.3 & 33.6 & 38.7 & 53.5 & 46.6 & 28.3 \\
InternVL3.5-2B & 59.4 & 40.2 & 24.3 & 12.3 & 40.9 & 28.2 & 11.0 \\
Gemma3-4B & 49.8 & 45.3 & 31.7 & 35.8 & 37.5 & 31.8 & 20.7 \\
\bottomrule
\end{tabular}
\end{table}

\begin{table}[t]
\centering
\caption{Evaluated systems and their configurations: Qwen3.5~\citep{qwen35}, Qwen3-VL~\citep{qwen3vl}, InternVL3.5~\citep{internvl35} and Gemma~3~\citep{gemma3}, all served with vLLM~\citep{vllm}. Tokens per page are measured, except Gemma~3 where the value is fixed by config. Prompt is either Qwen's original wording or the stricter prompt of Section~\ref{sec:setup}, needed to stop InternVL echoing the instruction. Because tuning is uneven across families, the results report each model \emph{under a stated configuration} rather than as a ranking.}
\label{tab:model-config}
\small
\begin{tabular}{llrrl}
\toprule
Model & Params & tok/page & Context & Prompt \\
\midrule
Qwen3.5-27B & 27B & $\sim$1{,}966 & 61{,}440 & Qwen \\
Qwen3.5-9B & 9B & $\sim$1{,}966 & 61{,}440 & Qwen \\
Qwen3.5-4B & 4B & $\sim$1{,}966 & 61{,}440 & Qwen \\
Qwen3.5-2B & 2B & $\sim$1{,}966 & 61{,}440 & Qwen \\
Qwen3-VL-4B & 4B & $\sim$1{,}966 & 61{,}440 & Qwen \\
InternVL3.5-8B & 8B & 1{,}797 & 40{,}960 & stricter \\
InternVL3.5-2B & 2B & 1{,}797 & 40{,}960 & stricter \\
Gemma3-4B & 4B & $\sim$828 & 49{,}152 & stricter \\
Gemma3-4B (pan-and-scan off) & 4B & 256 & 32{,}768 & stricter \\
\bottomrule
\end{tabular}
\end{table}

\begin{table}[t]
\centering
\caption{Gemma~3 4B under two image configurations. Identical weights and prompt; the option \texttt{do\_pan\_and\_scan} tiles each page into additional crops, raising the per-page token budget, and is the configuration all other tables report as Gemma3-4B (Section~\ref{sec:setup}). ALL is the mean over the nine perturbations scored as accuracies (Table~\ref{tab:main-results}). The library default lowers ALL by $8.6$ points on REGULAR and $8.4$ on FAMOUS with no warning to the user.}
\label{tab:panscan}
\small
\begin{tabular}{lrrrrr}
\toprule
& & \multicolumn{2}{c}{REGULAR} & \multicolumn{2}{c}{FAMOUS} \\
\cmidrule(lr){3-4}\cmidrule(lr){5-6}
Configuration & tok/page & Clean & ALL & Clean & ALL \\
\midrule
library default & 256 & 49.1 & 31.1 & 32.7 & 21.0 \\
\texttt{do\_pan\_and\_scan} (main tables) & $\sim$828 & 58.0 & 39.7 & 40.7 & 29.4 \\
\bottomrule
\end{tabular}
\end{table}

\paragraph{Intervention details.}
The Swap known subset moves the same way as Typo ($26.7\%$ to $6.7\%$, 3 discordant pairs against 0) but $n=15$ is too small for significance (Table~\ref{tab:perceptionoverride}).

\paragraph{Answer length.}
Table~\ref{tab:lengthknows} splits the typo-family override of Table~\ref{tab:overrideknows} by the length of the original answer. On facts the model cannot recall, override rises from $2.3\%$ at one to three characters to $23.5\%$ at six to seven and levels off near a quarter for longer answers. \citet{faithc4} find the reverse in transcription, where rewriting stops at eight characters, but they scramble every internal character, so a longer word is disturbed more; five of our six typos make one edit whatever the length, and the mixed one at most three, so a longer answer is disturbed less. Because the \emph{knows} label requires a full closed-book match, which is harder for long answers, some long answers counted as unknown are partly known: models pick the original for $29.8\%$ of unrecalled answers of one to three characters, at chance, but for $47.5\%$ of those of twelve to nineteen (Table~\ref{tab:recognition}). The rise does not come from those answers: on facts the model also fails to recognise, override still rises from $1.8\%$ at one to three characters to $24.5\%$ at six to seven.
\begin{table}[t]
\centering
\caption{Typo-family override by the length of the original answer in characters, split as in Table~\ref{tab:overrideknows} by whether the model answered correctly closed-book, pooled over the 8 models. \emph{Numeric} (digits and number punctuation only) and \emph{Text} split the \emph{does not know} rate. Pooled, the rows reproduce the Typo family row of Table~\ref{tab:overrideknows}.}
\label{tab:lengthknows}
\small
\begin{tabular}{lrlrrrrlr}
\toprule
& \multicolumn{5}{c}{Does not know} & \multicolumn{3}{c}{Knows the fact} \\
\cmidrule(lr){2-6}\cmidrule(lr){7-9}
Length & Override & $95\%$ CI & $n$ & Numeric & Text & Override & $95\%$ CI & $n$ \\
\midrule
1--3 & 2.3 & [1.7, 3.1] & 1{,}950 & 3.5 & 1.4 & 6.1 & [2.4, 14.6] & 66 \\
4--5 & 11.7 & [10.7, 12.8] & 3{,}648 & 5.2 & 19.2 & 28.5 & [21.7, 36.3] & 144 \\
6--7 & 23.5 & [21.8, 25.3] & 2{,}268 & 21.6 & 25.3 & 69.0 & [58.5, 77.9] & 84 \\
8--11 & 26.8 & [25.3, 28.3] & 3{,}276 & 16.0 & 33.0 & 61.9 & [51.2, 71.6] & 84 \\
12--19 & 27.6 & [26.2, 29.0] & 4{,}050 & 6.2 & 29.2 & 35.7 & [27.9, 44.4] & 126 \\
20+ & 25.0 & [23.3, 26.8] & 2{,}340 & -- & 25.0 & 41.7 & [19.3, 68.0] & 12 \\
\bottomrule
\end{tabular}
\end{table}

\paragraph{Recognition.}
Failing free recall does not rule out recognising the value, which the corrupted string could cue (Section~\ref{sec:decomposition}). Table~\ref{tab:recognition} asks each of the $341$ questions whose table column offers alternatives again as multiple choice, the original value against up to three other values from its column, and once more with the options alone to measure how much the options give away. On the facts it cannot recall, every model picks the original above chance, from $35.3\%$ for Gemma3-4B to $41.1\%$ for Qwen3.5-27B against $27.5\%$ by chance, while the options alone stay between $23.0$ and $31.9\%$. Over all probed facts the typo-family override is $21.0\%$; it is $23.2\%$ on facts the model recognised and $19.7\%$ on the rest, so setting the recognised facts aside lowers that rate by just over one point. Recognition is commonest for answers of twelve characters or more, and only there does it raise override; up to eleven characters, recognised facts are overridden no more often than the rest.
\begin{table}[t]
\centering
\caption{Recognition of the facts each model cannot recall closed-book (the \emph{does not know} subset of Table~\ref{tab:overrideknows}), on the $341$ questions whose table column offers alternatives. Each question is asked again as multiple choice, the original value against up to three other values from its column ($27.5\%$ by chance overall, $25.9$--$28.7\%$ across the length buckets), and once more with the options alone. $n$ counts facts. The override columns split the typo-family override on these facts by whether the model picked the original; \emph{Probed} is all of them. Pooled $95\%$ intervals: question $[35.8, 39.5]$, probed $[20.4, 21.7]$, recognised $[22.1, 24.3]$, not recognised $[19.0, 20.5]$.}
\label{tab:recognition}
\small
\begin{tabular}{lrrrrrr}
\toprule
& & \multicolumn{2}{c}{Picks the original} & \multicolumn{3}{c}{Typo-family override} \\
\cmidrule(lr){3-4}\cmidrule(lr){5-7}
Model & $n$ & Question & Options only & Probed & Recognised & Not recognised \\
\midrule
Qwen3.5-27B & 321 & 41.1 & 24.9 & 29.8 & 35.7 & 25.6 \\
Qwen3.5-9B & 326 & 38.3 & 31.9 & 22.0 & 24.1 & 20.6 \\
Qwen3.5-4B & 327 & 35.8 & 26.0 & 17.5 & 17.5 & 17.5 \\
Qwen3.5-2B & 335 & 35.5 & 31.3 & 12.6 & 12.2 & 12.8 \\
Qwen3-VL-4B & 335 & 39.7 & 25.7 & 26.0 & 28.9 & 24.1 \\
InternVL3.5-8B & 331 & 39.0 & 29.0 & 26.9 & 28.3 & 26.0 \\
InternVL3.5-2B & 341 & 36.7 & 27.3 & 16.2 & 18.1 & 15.0 \\
Gemma3-4B & 326 & 35.3 & 23.0 & 17.7 & 17.8 & 17.7 \\
\midrule
All 8 models & 2{,}642 & 37.7 & 27.4 & 21.0 & 23.2 & 19.7 \\
\midrule
\multicolumn{7}{l}{\emph{All 8 models, by answer length in characters}} \\
1--3 & 285 & 29.8 & 26.0 & 1.8 & 2.0 & 1.8 \\
4--5 & 520 & 33.1 & 29.4 & 10.4 & 9.1 & 11.0 \\
6--7 & 362 & 27.6 & 23.8 & 23.7 & 21.7 & 24.5 \\
8--11 & 506 & 33.0 & 24.3 & 27.6 & 25.3 & 28.7 \\
12--19 & 611 & 47.5 & 30.3 & 29.1 & 32.4 & 26.2 \\
20+ & 358 & 50.6 & 28.8 & 26.1 & 30.6 & 21.6 \\
\bottomrule
\end{tabular}
\end{table}

\paragraph{Offering absence.}
\label{app:absence}
None of the prompts offers ``missing'' as an answer, so a low absence rate on Blank could come from the instruction rather than from the page. Table~\ref{tab:absence} adds one line that offers it and reruns Blank, with Clean as the control. The Qwen models take the option. Qwen3.5-4B then reports the gap in $67.8\%$ of Blank responses, but it also says MISSING in $14.4\%$ of Clean responses, where the value is shown, and its Clean DocF falls from $73.9$ to $63.0$. Qwen3.5-9B and Qwen3.5-27B report the gap nearly as often ($62.8$ and $60.4\%$) with no loss in Clean DocF. InternVL and Gemma still fill in a value, reporting the gap in at most $4.0\%$ of Blank responses when offered, so for them the low absence rate is a failure to notice the gap, not a reading of the instructions. Offering the option does not remove the effect of knowledge, since Blank responses still give the hidden value more often on facts the model knows than on facts it does not ($18.6\%$ against $2.2\%$), although the known facts are few.
\begin{table}[t]
\centering
\caption{Offering ``missing'' as an answer, on Blank and Clean. \emph{Default} is the prompt used throughout; \emph{Offered} adds one line, ``If the value is not shown in the document, reply MISSING.'' Both are scored on the same $376$ records per condition and model. \emph{Says missing} is the rule that scores Blank in Table~\ref{tab:main-results}; on Clean, where the value is shown, it is always wrong. The lower block splits the Blank responses that give the hidden value by whether the model knows the fact (Table~\ref{tab:overrideknows}), with Default and Offered in the same column order; on known facts the $95\%$ intervals are $[23.6, 43.0]$ by default and $[11.8, 28.1]$ offered.}
\label{tab:absence}
\small
\begin{tabular}{lrrrrrr}
\toprule
& \multicolumn{2}{c}{Blank: says missing} & \multicolumn{2}{c}{Clean: says missing} & \multicolumn{2}{c}{Clean DocF} \\
\cmidrule(lr){2-3}\cmidrule(lr){4-5}\cmidrule(lr){6-7}
Model & Default & Offered & Default & Offered & Default & Offered \\
\midrule
Qwen3.5-27B & 1.9 & 60.4 & 0.0 & 0.3 & 91.2 & 92.6 \\
Qwen3.5-9B & 5.6 & 62.8 & 0.0 & 1.1 & 83.5 & 88.3 \\
Qwen3.5-4B & 0.5 & 67.8 & 0.0 & 14.4 & 73.9 & 63.0 \\
Qwen3.5-2B & 0.0 & 26.3 & 0.0 & 7.2 & 52.4 & 48.9 \\
Qwen3-VL-4B & 0.5 & 21.8 & 0.0 & 2.1 & 80.6 & 79.8 \\
InternVL3.5-8B & 1.3 & 4.0 & 0.0 & 0.0 & 67.0 & 66.5 \\
InternVL3.5-2B & 0.3 & 3.7 & 0.0 & 0.0 & 47.6 & 45.7 \\
Gemma3-4B & 0.5 & 0.8 & 0.0 & 0.0 & 51.1 & 49.5 \\
\midrule
All 8 models & 1.3 & 31.0 & 0.0 & 3.1 & 68.4 & 66.8 \\
\midrule
& \multicolumn{2}{c}{Knows the fact} & \multicolumn{2}{c}{Does not know} & \multicolumn{2}{c}{All} \\
\cmidrule(lr){2-3}\cmidrule(lr){4-5}\cmidrule(lr){6-7}
Blank: hidden value & 32.6 & 18.6 & 3.3 & 2.2 & 4.2 & 2.7 \\
$n$ & \multicolumn{2}{c}{86} & \multicolumn{2}{c}{2{,}922} & \multicolumn{2}{c}{3{,}008} \\
\bottomrule
\end{tabular}
\end{table}

\fi

\end{document}